\documentclass[10pt,letterpaper,twocolumn]{article}
\usepackage[T1]{fontenc}
\usepackage{amsmath,amssymb,mathptmx}
\usepackage[textwidth=7.05in,top=.78in,bottom=.77in,footskip=.34in]{geometry}
\usepackage{graphicx,booktabs,tabularx,array}
\usepackage[numbers,sort&compress]{natbib}
\usepackage[font=small,labelfont=bf,labelsep=period,justification=justified,singlelinecheck=false]{caption}
\usepackage{titlesec}
\usepackage{microtype,xurl,balance}
\usepackage[hidelinks]{hyperref}
\hypersetup{pdftitle={Automatic Generation of WAIS-IV-Inspired Cognitive Test Forms},pdfauthor={CHEN YIWEI},pdfsubject={Automatic item generation and exposure control for repeated cognitive assessment}}
\titleformat{\section}{\fontsize{12.5}{14}\selectfont\bfseries}{\thesection}{.7em}{}
\titleformat{\subsection}{\fontsize{10.5}{12}\selectfont\bfseries}{\thesubsection}{.6em}{}
\titlespacing*{\section}{0pt}{10pt plus 2pt minus 1pt}{4pt}
\titlespacing*{\subsection}{0pt}{6pt plus 2pt minus 1pt}{3pt}

\newcolumntype{Y}{>{\raggedright\arraybackslash}X}
\newcommand{\zfive}{\mathbb{Z}_5}
\newcommand{\figref}[1]{Figure~\ref{#1}}
\newcommand{\tabref}[1]{Table~\ref{#1}}
\begin{document}
\twocolumn[{
\begin{center}
{\fontsize{19.8}{22}\selectfont\bfseries Automatic Generation of\\WAIS-IV-Inspired Cognitive Test Forms\par}
\vspace{5pt}
{\large CHEN YIWEI\par}
Independent Researcher\\
{\small\href{mailto:yc6694156@gmail.com}{yc6694156@gmail.com}\qquad\href{https://jimmy00415.github.io/wais-iv-studio/matrix.html?bank=v2\&id=10000000000}{\underline{Try a sample item}}\qquad\href{https://github.com/jimmy00415/wais-iv-studio}{\underline{Participant interface on GitHub}}}
\end{center}
\begin{center}\begin{minipage}{.91\textwidth}
\begin{center}\textbf{Abstract}\end{center}
\noindent
The Wechsler Adult Intelligence Scale, Fourth Edition (WAIS-IV), samples four domains of adult cognition through tasks ranging from reconstructing block patterns to recalling digit sequences. Repeating a fixed form exposes a respondent to the same material, making it difficult to separate memory for an answer from performance on a new item. We present a system that generates and scores original US-English research forms modeled on all 15 WAIS-IV subtest types. All 2,504 screens in eight complete forms passed automated scoring checks. In the four verbal subtests, 280 targets yield $6.27\times10^{60}$ distinct sets of 92 under fixed quotas. Two independently and uniformly sampled sets share 33.07 targets on average. Our sampler realizes every overlap from 0 to 92 while holding the other eleven subtests fixed. In one pair with no shared targets, 67 of the 92 correct answer strings on the second form had appeared as distractors in the same subtest on the first. These controls support experiments on repeated exposure in people and foundation models. The evaluation uses generated forms and algorithmic solvers.
\end{minipage}\end{center}
\vspace{3pt}
\begin{minipage}{\textwidth}
\captionsetup{hypcap=false}\centering\includegraphics[width=\linewidth]{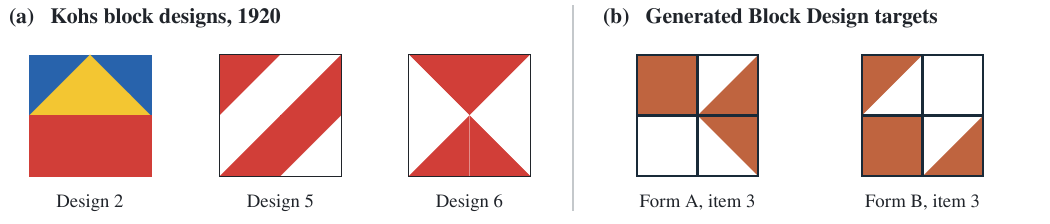}
\captionof{figure}{The block-copying task across two media. (a) Three designs from Kohs's historical test, redrawn using the color names in the published legend (Chart~I, p.~360) \citep{kohs1920}. (b) Two targets from the same position on different generated forms, shown in the generator's colors. A respondent reconstructs the pattern with physical blocks in (a) and by selecting each digital face in (b).}\label{fig:blocks}
\end{minipage}
\vspace{6pt}
}]

\section{Introduction}
Two adults can obtain the same overall score on the Wechsler Adult Intelligence Scale, Fourth Edition (WAIS-IV), with different profiles of performance. The US edition reports a Full Scale IQ and four index scores for verbal comprehension, perceptual reasoning, working memory and processing speed. Ten core subtests contribute to these scores and five supplemental subtests extend the range of tasks \citep{pearson,daniel2012}. This breadth matters for experiments. A change in performance might be specific to recalling a sequence, or it might also appear when a respondent searches a field of symbols or reconstructs a spatial pattern.

Repeated assessment makes that distinction harder to interpret. In a study of 54 young adults retested on the WAIS-IV after three or six months, Full Scale IQ rose by about seven points on average \citep{estevis2012}. Several explanations are compatible with such a gain. The second administration might evoke a remembered answer, the instructions might be more familiar, or a procedure learned on the first occasion might transfer to new problems. Worked examples raise a similar question for foundation models. To isolate prior exposure, researchers must control which content recurs.

A useful starting point is the operation that determines the answer. In work on Raven-like matrices, researchers identify relations in a reference task and generate new instances that obey those relations \citep{matzen2010,wang2015}. Consider the block patterns in \figref{fig:blocks}. The target changes from trial to trial, but the respondent's job remains to reconstruct an arrangement of faces. On a digital board, the arrangement itself gives an answer key. In Digit Span, the corresponding operation can be a reversal of the presented sequence. These operations give different criteria for when two items repeat content.

We implement this approach for all 15 US WAIS-IV subtest types and test its consequences for repeated assessment. First, we recover answers from generated items and check them with the grader used during administration. Second, we give an exact sampler that lets an investigator prescribe how many previously tested verbal targets return. Third, we examine the information available from other cues. A previously shown distractor can become a correct answer, and a set of spatial alternatives can disclose information about a hidden question. Researchers can check these properties before collecting responses.

\begin{table*}[t]\centering\small
\caption{Translation of the US WAIS-IV subtest structure into original research tasks. The second column summarizes the reference operation \citep{pearson,daniel2012}. The remaining columns describe this system. Counts are screens in a full age-30 research form.}\label{tab:coverage}
\renewcommand{\arraystretch}{1.08}
\begin{tabularx}{\textwidth}{@{}l Y Y Y r@{}}\toprule
Subtest & WAIS-IV task operation & Generated task and basis for scoring & Content tracked across forms & Screens\\\midrule
\multicolumn{5}{@{}l}{\itshape Verbal comprehension}\\
Similarities & Explain a shared attribute & Select the authored relation for two examples & Relation target &18\\
Vocabulary & Name a picture or define a word & Select a pictured noun or the sense of a word in a sentence & Noun or word sense &30\\
Information & Answer a factual question & Select the answer to the authored factual prompt & Factual target &26\\
Comprehension & Explain a practical judgment & Select the reference rationale for a situation & Judgment target &18\\[2pt]
\multicolumn{5}{@{}l}{\itshape Perceptual reasoning}\\
Block Design & Copy a design using blocks & Reproduce tile faces on a digital board & Ordered face grid &14\\
Matrix Reasoning & Complete a visual matrix or series & Apply a relative rotation, a demonstrated rule or a feature progression & Ordered shape pair, demonstration or series drawing &26\\
Visual Puzzles & Identify pieces that make a target & Select the colored triple that fits the target & Normalized target image signature &26\\
Figure Weights & Infer which option balances a scale & Solve equalities with positive object masses & Scale drawing &27\\
Picture Completion & Identify a missing feature & Select the named part omitted from an authored plate & Object and omitted part &24\\[2pt]
\multicolumn{5}{@{}l}{\itshape Working memory}\\
Digit Span & Repeat or reorder a digit stream & Apply forward recall, reversal or sorting to presented digits & Recall rule and digit stream &48\\
Arithmetic & Solve a mental arithmetic problem & Count pictured objects or evaluate a written story & Tray quantities or grammar and numerical inputs &22\\
Letter--Number Sequencing & Reorder a mixed sequence & Separate and sort the two token classes & Class-order rule and stream &30\\[2pt]
\multicolumn{5}{@{}l}{\itshape Processing speed}\\
Symbol Search & Scan for target symbols & Determine target presence in each of 60 rows & Ordered glyph rows &1\\
Coding & Write symbols using a digit key & Apply a displayed legend to 135 digit positions & Legend and digit stream &1\\
Cancellation & Mark designated visual targets & Locate target types in each 96-site field & Target types and ordered field &2\\ \bottomrule
\end{tabularx}
\end{table*}

\section{Task construction and scoring}
\label{sec:design}
\subsection{From reference operation to digital response}
\begin{figure*}[t]\centering
\includegraphics[width=\textwidth]{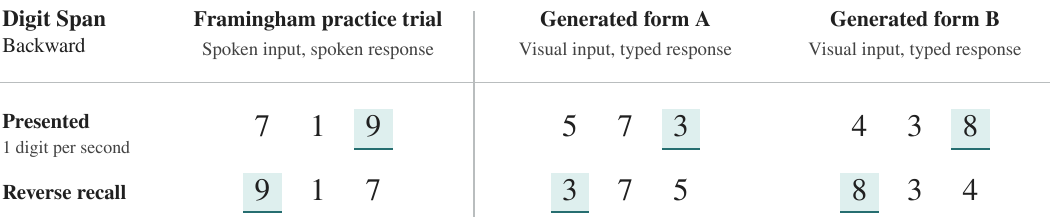}
\caption{Backward digit recall. The left column gives the first practice example from the published Framingham Digit Span protocol \citep{framingham}. The other columns give the streams issued at position 21 on generated forms with seeds 9021 and 9022. The underlined digit is presented last and recalled first. Both generated keys earned full credit.}\label{fig:span}
\end{figure*}

For each subtest we specify what the respondent sees or hears, which operation determines a full-credit answer, and which feature to track across forms. Consider the historical backward-recall practice trial in \figref{fig:span}. In the Framingham protocol, an examiner speaks three digits and the respondent says them in reverse order \citep{framingham}. Two generated forms put a different three-digit stream at the same position. The example uses visual presentation and typed recall. The reversal and the one-second cadence carry over; listening, speaking, reading and typing place different demands on a respondent.

\tabref{tab:coverage} gives the corresponding design choices for the complete battery. WAIS-IV Vocabulary includes oral definitions; in the generated verbal items, the respondent recognizes a designated sense among four alternatives. Coding replaces writing symbols with choosing glyphs from a palette. Such changes determine which responses can be scored automatically. The construction bands constrain the material eligible at each position. Establishing its empirical difficulty requires response data.

\subsection{Which changes preserve an answer?}
\begin{figure*}[t]\centering
\includegraphics[width=.91\textwidth]{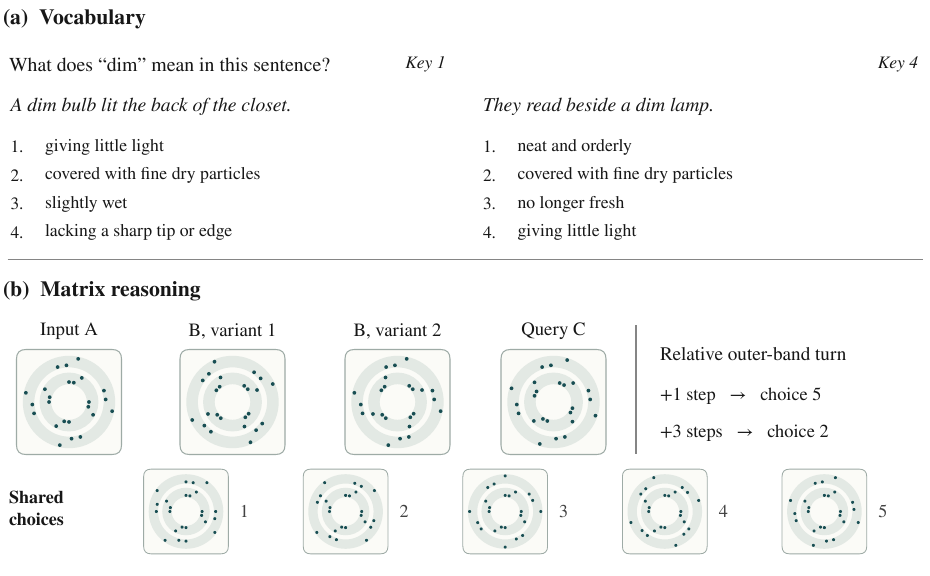}
\caption{Two matched pairs from the generator. (a) Two realizations of the same vocabulary target, \emph{dim}, retain the intended meaning while varying the context and choices. (b) Two relative-rotation items vary only demonstration output $B$. The input $A$, query $C$ and the ordered alternatives are identical. Each variant's indicated transformation selects a different alternative. The key annotations are supplied for the reader.}\label{fig:examples}
\end{figure*}

Two pairs of items illustrate why a generator needs a distinct definition of repeated content for each task (\figref{fig:examples}). In Vocabulary, two sentences use \emph{dim} in the same sense. Both presentations test the same semantic target even as the context and alternatives change. In the spatial analogy, both variants keep the input, the query and all five alternatives fixed. Changing only the demonstrated output changes the relative rotation, and the correct response moves from choice 5 to choice 2. Here, reading the demonstration is necessary to distinguish the two keys.

The system selects an age profile, subtest and position, then samples an eligible item state or decodes a supplied address. A task-specific verifier recovers a full-credit response from the stimulus using the declared grammar or semantic reference. The production grader checks that response against the private key. Some tasks award partial credit or accept multiple responses. The form and item identifiers, alongside the generation settings, support replay.

\subsection{Checks on the delivered forms}
Full forms have 313 screens across 15 subtests for ages 16--69. At ages 70--90, omitting Letter--Number Sequencing, Figure Weights and Cancellation leaves 254 screens. The ten-subtest core contains 212 screens. A screen may contain one memory trial or an entire timed worksheet.

All 2,504 screens across eight age-30 full forms passed three checks: the recovered response earned full credit, a blank earned zero, and a deliberately altered response lost credit. We also checked every answer key for the 32,434 distinct written Arithmetic problems across ten grammars. Submitting canonical responses through one complete 313-screen administration yielded 576 of 576 points with feedback withheld until completion. For a verbal item these checks verify agreement with the authored meaning. A reader's judgment of whether two alternatives are equally defensible is an empirical question.

\section{Test assembly with prescribed overlap}
\label{sec:assembly}
\subsection{Verbal targets and independent forms}
Define a \emph{target} as the authored relation, word sense, object, fact or judgment that determines the correct response. Each full form draws 92 targets in the four verbal subtests from 280 across 21 disjoint strata. Each stratum fixes a subtest and construction band, with a separate pool for picture naming. In stratum $i$, let $n_i$ denote the number of available targets and $k_i$ the required number on a form (\tabref{tab:pools}).

\begin{table}[t]\centering\small
\caption{Verbal target pools and per-form quotas. The vocabulary row starts with the picture-naming pool. The other entries follow the order of the five construction bands.}\label{tab:pools}
\setlength{\tabcolsep}{3pt}
\begin{tabular}{@{}l l l r@{}}\toprule
Subtest & Pool sizes & Quotas & Total\\\midrule
Similarities & $5\times10$ & $3,4,4,4,3$ & 18\\
Vocabulary & $10;5\times16$ & $3;1,7,8,7,4$ & 30\\
Information & $5\times18$ & $4,6,6,6,4$ & 26\\
Comprehension & $5\times10$ & $3,4,4,4,3$ & 18\\\bottomrule
\end{tabular}
\end{table}

Each subset has an integer rank among the possible $k_i$-subsets in its stratum. Mixed-radix indexing combines those ranks into an address for a complete target set. The number of such addresses is
\begin{equation}
  Q=\prod_i\binom{n_i}{k_i}\simeq 6.27049\times10^{60}.
  \label{eq:size}
\end{equation}
This count holds the other subtests fixed. Prompt variants, distractors and permutations of targets or choices all leave this count unchanged.

\begin{figure*}[t]\centering
\includegraphics[width=\textwidth]{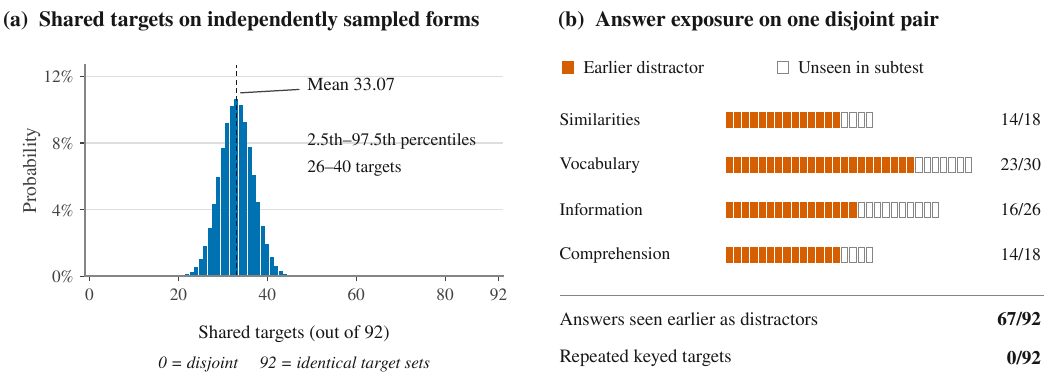}
\caption{Two ways to encounter familiar verbal content. (a) Exact distribution of the number of shared targets for a fixed reference and an independent uniform second form. (b) A separate history-aware pair shares zero keyed targets. Each square represents one second-form answer. Filled squares mark answers that appeared as distractors in the same subtest on the first form.}\label{fig:distribution}
\end{figure*}

Consider a first form with any fixed address. For an independent uniform second address, each previously selected target in stratum $i$ has inclusion probability $k_i/n_i$. The expected number shared in that stratum is thus $k_i^2/n_i$. The total overlap $X$ is a sum of independent hypergeometric variables. Its mean is 33.0653 targets, its standard deviation is 3.748, and its 2.5th and 97.5th percentiles are 26 and 40 (\figref{fig:distribution}). The probability of repeating the entire target set is $1/Q$. The probability that the two sets share no targets is also small, $7.26\times10^{-25}$. Almost every independently drawn pair introduces new targets and repeats some old ones.

\subsection{Conditional sampling}
Suppose the investigator wants exactly 20 of the 92 targets to repeat. Drawing independent forms and rejecting those with the wrong overlap wastes most draws when the requested count lies in a tail. To sample directly, partition the address space by overlap. For a reference set with $k_i$ targets in stratum $i$, exactly
\begin{equation}
 g_i(j)=\binom{k_i}{j}\binom{n_i-k_i}{k_i-j}
 \label{eq:local}
\end{equation}
subsets contain $j$ reference targets. Let $F_i(s)$ count the ways to fill strata $i$ through $b$ with $s$ shared targets in total. Set $b=21$, with $F_{b+1}(0)=1$ and the other terminal counts zero. Working backward gives
\begin{equation}
 F_i(s)=\sum_{j=0}^{k_i}g_i(j)F_{i+1}(s-j).
 \label{eq:dp}
\end{equation}
Counts at negative indices are zero. The probability mass in \figref{fig:distribution} at $s$ is $F_1(s)/Q$.

For a requested overlap $s$, select a uniform integer from $0$ through $F_1(s)-1$. In the first stratum, assign a block of $g_1(j)F_2(s-j)$ integers to each feasible $j$. The selected block fixes the number of shared targets. Within that block, division by $F_2(s-j)$ yields the rank of the pair of subsets of shared and new targets. The remainder selects the suffix. Repeat this operation in the remaining strata, and pass the resulting ordinary form address to the renderer.

This procedure samples uniformly because each legal form has exactly one decomposition into a shared subset, a new subset and a suffix. Conversely, each such decomposition yields one form. Since $n_i\geq 2k_i$ in every stratum, all $j$ from zero to $k_i$ are feasible. Every total overlap from zero through 92 is therefore attainable for every reference form. For $b$ strata, total quota $K$ and maximum stratum quota $k_{\max}$, constructing the count table takes $O(bKk_{\max})$ integer operations and $O(bK)$ stored integers.

To test the complete intervention, we fixed reference address $10^{10}$ and presentation seed 9021, and drew one conditional rank for each of the 93 requested counts. Every form rendered, every target count matched its request, and rank recovery returned each selected address. All 221 screen records outside the four verbal subtests matched their counterparts on the reference form in every condition. On a separate three-stratum example with a mandatory repeat, exhaustive enumeration verified the one-to-one correspondence for all 90 target sets.

\section{Exposure across administrations}
\subsection{Sequential allocation}
For a study with more than two sessions, the generator can use its record of previously keyed targets. Within each stratum it selects the least frequently used eligible targets, with distinct targets on each form. Starting from an empty history, a stratum with $u$ unused targets contributes exactly $\min(u,k_i)$ new targets on the next form. Consequently, after $t$ forms, the cumulative number of distinct targets $D_t$ and the number of targets on form $t$ that have previously been keyed, $R_t$, are
\begin{align}
 D_t&=\sum_i\min(n_i,tk_i),\nonumber\\
 R_t&=92-(D_t-D_{t-1}),\qquad D_0=0.
 \label{eq:depletion}
\end{align}
This policy attains the maximum possible cumulative coverage at each prefix of the series. Two disjoint forms are possible. On the third, 30 targets must return given those first two forms. By form eight, the series has covered 272 of the 280 targets, and 91 of the 92 current targets are repeats. The remaining unused targets belong to a stratum that contributes only one position to each form.

\begin{figure*}[t]\centering
\includegraphics[width=.88\textwidth]{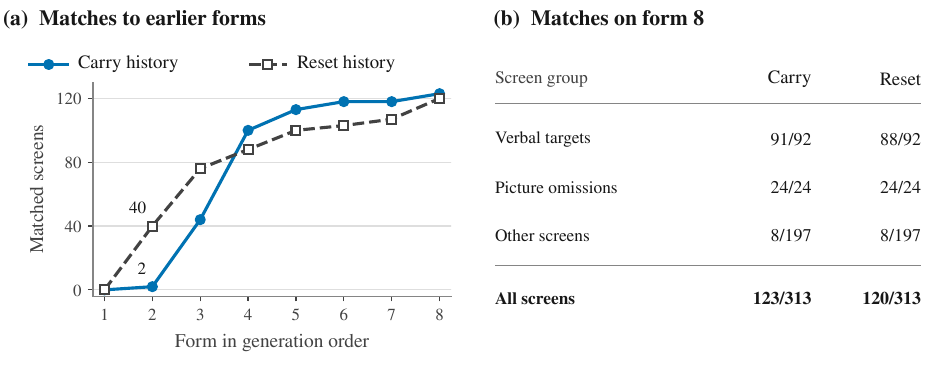}
\caption{Content reuse across eight administrations. (a) Two sequences use matched seeds. One carries allocation history for verbal targets and picture omissions, and the other resets it before each form. Each plotted count compares the current form with all earlier forms in its sequence. (b) Decomposition of the form-eight totals by content type. The denominators count screens in that group.}\label{fig:serial}
\end{figure*}

We generated two age-30 sequences with seeds 9021 through 9028, carrying allocation history for verbal targets and picture omissions in one sequence and resetting it before each form in the other. Both arms retained a separate record of what had been issued. With history, two of 313 screens on the second form matched earlier content, one digit sequence and one normalized visual-puzzle target. Resetting the history gave 40 matches, including 28 verbal targets. By form eight the totals were 123 and 120, respectively (\figref{fig:serial}). Earlier coverage of more distinct targets leaves fewer unused for later sessions. These counts describe one matched sequence. The units in \tabref{tab:coverage} explain why a repeated timed sheet and a repeated word sense should be interpreted separately.

\subsection{Exposure to correct answers as distractors}
A second form can introduce all-new \emph{keyed} targets and still contain familiar answers (\figref{fig:distribution}b). In the first pair of forms with carried history, 67 of the 92 correct answer strings on the second form had appeared as distractors in the same subtest on the first. The counts were 14 of 18 for Similarities, 23 of 30 for Vocabulary, 16 of 26 for Information and 14 of 18 for Comprehension.

The design also gives an expected value for this quantity. Each target belongs to a group of $c$ possible answers. The generator samples three distractors uniformly from the other $c-1$ members, without replacement. A factual stratum can contain several such groups. Under uniform disjoint selection, conditional on target $y$ being keyed on the second form, the first form's $k$ targets in its stratum are a uniform subset of the other $n-1$ targets. Let $L$ count those in $y$'s peer group. Its distribution is hypergeometric with population $n-1$, $c-1$ marked members and $k$ draws. With independent draws of foils across items, the probability that $y$'s answer appeared as a foil is
\begin{equation}
 1-\mathbb{E}\!\left[\left(1-\frac{3}{c-1}\right)^L\right].
 \label{eq:foils}
\end{equation}
Weighting each target by its inclusion probability $k/n$ gives an expected 68.08 of 92 second-form answers previously displayed as distractors. The calculation concerns text that the observer could have seen, regardless of whether the first-form key was disclosed.

\subsection{Accuracy from the choices alone}
Consider an observer who knows the task, stratum, inventory and sampling law and sees the four alternatives, but cannot see the current question. With a uniform target and no first-form information, each member of the displayed quartet has equal probability of being correct. Enumeration of all 11,470 possible unordered quartets across the 21 strata confirms the optimum of $1/4$. For picture naming, the image is withheld.

Now give the observer the first form's keys and the information that the second form is disjoint. The observer can eliminate any choice that was previously keyed. If $J$ of the three foils had this status, $4-J$ candidates remain equiprobable. Under a uniform first form and a uniformly chosen disjoint second form, $J$ is hypergeometric with population $n-1$, $k$ marked members and three draws. The best single-guess accuracy, averaged over a random second-form verbal position, is then
\begin{equation}
 \frac{1}{92}\sum_i k_i\,\mathbb E\!\left[\frac{1}{4-J_i}\right]
 =\frac{789407}{2009280}\simeq 39.29\%.
 \label{eq:accuracy}
\end{equation}
The observer sees no other second-form items. Such knowledge could come from a set of worked examples with answers. The default assessment runner withholds item feedback. The result characterizes a particular information condition and makes no assumption about what a typical respondent remembers.

\section{Evidence required by a spatial analogy}
The same distinction between the intended operation and the available cues applies within a single visual item. In an analogy $A\to B$, the respondent observes a demonstration and selects the result of applying its rule to a query $C$. An early grid generator offered five transformed images of $C$ drawn from the eight symmetries of a square. For a motif with eight distinct poses, these choices identify a hidden $C$. Two source poses give identical choices only if their relative symmetry leaves the five allowed moves unchanged under right multiplication. The order of that stabilizer divides both five and eight, so it is one. A solver given $A,B$ and the choices recovered the correct answer on all 1,000 sampled grid items with $C$ hidden.

The relative-rotation pair in \figref{fig:examples} shows how to make the answer depend on both the demonstration and the query. Each disk contains two patterned bands. Write $a,c,r$ for independent uniform phases in $\zfive$, the integers modulo five. Set the outer band's phase relative to the inner band to $a$ in $A$, $a+r$ in $B$ and $c$ in $C$. Give each panel an independent display orientation and offer all five possible query outcomes. Complete geometry identifies the relative phases and gives the unique correct option, at phase $c+r$. Hiding $C$ removes $c$, hiding $B$ removes the observation that determines $r$, and hiding $A$ leaves only $a+r$. In each case the answer is uniform over the five choices, even for an observer who knows the generator. Showing only one band of $B$ has the same effect because the independent display orientation conceals its relative phase. The bound assumes the specified view without the item address, private key or feedback.

For a fixed pair of disks, enumeration of all $5^6=15{,}625$ phase and frame states reproduces these five-way ties. The catalogue contains 338 canonical band shapes. Assigning distinct shapes to the inner and outer bands gives $d=338\cdot337=113{,}906$ disks, and assigning distinct disks to demonstration and query gives $d(d-1)=12{,}974{,}462{,}930$ ordered pairs. The six phase coordinates yield 202,725,983,281,250 distinct three-panel stems. The stem itself identifies its address. Counting the choices in different orders would add nothing to this result.

On 1,000 sampled relative-rotation addresses, a solver recovered both the answer and the address from the rendered geometry in every case. On a separately sampled set of 1,000 items, a pixel-based solver recovered every key at widths of 250, 320 and 600 pixels. A brightness-weighted centroid observer attained 18.4\%, 21.3\% and 20.7\% at the same widths. The exact 20\% bound concerns the specified omission experiment. The centroid results measure the performance of one implemented observer.

Nine of the 26 Matrix Reasoning positions use relative rotation, four use rule discovery and thirteen use visual series. For the rule-discovery family, an additional check on 1,000 matched pairs varied only the second demonstration output. Every pair kept the query and alternatives fixed while changing the keyed response.

\section{Related work}
Automatic item generation builds on cognitive models that specify item features and their expected effects on responses \citep{embretson1999}. \citet{matzen2010} generated Raven-like problems and examined their human psychometric properties. \citet{wang2015} made the informativeness of distractors an explicit requirement for matrix construction. Procedural reasoning benchmarks have since supported controlled evaluation of machine solvers \citep{barrett2018,zhang2019}. Studies of matrix and language benchmarks have shown how response alternatives themselves can reveal an answer \citep{hu2021,balepur2024}. Dynamic reasoning evaluation likewise uses generated instances to test language models \citep{yang}.

Multiple-form assembly already uses finite pools and content constraints to construct test forms \citep{assembly}. Here the unit of overlap belongs to the task definition. This permits both direct selection of verbal overlap under a four-domain blueprint and an analysis of the information introduced by imposing disjointness. Published studies have compared people and language models on generated analogies and explored adaptations of Wechsler tasks \citep{webb2023,galatzer2024,hadar2025}.

\section{Discussion}
The item and form controls support two complementary study designs. To compare responses on the same material, a researcher can give a person and a model one recorded form with the same visible stimuli and permitted responses. To test the effect of prior content, the researcher can issue a second form with a prescribed number of previously keyed targets. The latter intervention goes beyond administering a fixed item set twice. The other eleven subtests stay fixed. Within the verbal subtests, prompts and distractors can also change. To attribute a score difference specifically to target repetition, a study would need to balance those changes across conditions. The exposure record covers only material presented within the study.

A common stimulus still requires a common description of access. A persistent transcript of a digit sequence permits rereading after the last digit has disappeared for a human respondent. Processing time for a remote model includes costs absent from a timed paper-and-pencil task. Modality, timing, tools, opportunities to revisit the stimulus and feedback determine how raw subtest scores can be compared. Empirical differences among generated matrix variants show why even a shared rule need not imply equivalent difficulty \citep{mars}. The reported scores are raw task points. Human norms, empirical item difficulties and a common human--model IQ scale would each require response data.

A researcher planning repeated administrations can now choose an exposure condition before producing either form. Fixing a target count makes the intended intervention reproducible. Recording the answer alternatives reveals a second source of familiarity that target counts alone would miss. Both quantities can enter a subsequent analysis of what respondents remember and what transfers to new problems.

\paragraph{Computational materials.}
Readers can \href{https://jimmy00415.github.io/wais-iv-studio/matrix.html?bank=v2\&id=10000000000}{try a scored relative-rotation item} or \href{https://jimmy00415.github.io/wais-iv-studio/}{generate a full form} in Cognitive Studio. The public \href{https://github.com/jimmy00415/wais-iv-studio}{GitHub repository} contains the participant interface. The ancillary files contain the conditional sampler, exact calculations, aggregate outputs and source records for the historical comparisons, including a color reconstruction of Kohs's thirteen designs. The study used generator revision 461376a (\emph{research-2}). The full authored inventory is held separately. OpenAI Codex assisted with audit implementation, figure preparation and manuscript drafting.

\balance
\bibliographystyle{abbrvnat}
\bibliography{references}
\end{document}